%% file: main.tex
\documentclass[letterpaper,10pt,conference]{ieeeconf}

\IEEEoverridecommandlockouts
\usepackage{mathtools}
\usepackage{amssymb}
\usepackage{graphicx}
\usepackage{booktabs}
\usepackage{bm}
\usepackage{multirow}
\usepackage{makecell}
\usepackage[dvipsnames]{xcolor}
\usepackage[normalem]{ulem}
\usepackage{cite}
\usepackage{algorithm}
\usepackage{algpseudocode}
\usepackage[hidelinks,bookmarks=true]{hyperref}

\newcommand{\revadd}[1]{{#1}}

\title{Quadrotor External-Wrench Estimation via \\ Physically Structured Residual Learning}

\author{\authorblockN{Xuanang Lei\textsuperscript{1,2},
  Yufei Jin\textsuperscript{1,2}, Shuyang Shi\textsuperscript{2},
  Fangcheng Zhu\textsuperscript{2}, and Yunfan Ren\textsuperscript{1,2}%
  \thanks{Project page \urlstyle{same}\url{https://orcabotics.github.io/warp-external-wrench/}.}%
  \thanks{This work has been submitted to the IEEE for possible publication. Copyright may be transferred without notice, after which this version may no longer be accessible.}}%
  \authorblockA{\textsuperscript{1}\,Tongji University \qquad
    \textsuperscript{2}\,WorldMind}}
\hypersetup{pdftitle={Quadrotor External-Wrench Estimation via Physically Structured Residual Learning},
  pdfauthor={Xuanang Lei, Yufei Jin, Shuyang Shi, Fangcheng Zhu, Yunfan Ren}}

\begin{document}

\maketitle
\vspace{-1.25em}
\thispagestyle{empty}
\pagestyle{empty}

\input{sections/abstract}

\input{sections/introduction}
\input{sections/related_work}
\input{sections/preliminaries}
\input{sections/methodology}
\input{sections/experiments}
\input{sections/conclusion}


\bibliographystyle{IEEEtran}
{\renewcommand{\baselinestretch}{0.95}\selectfont
\bibliography{references}}

\end{document}

%% file: sections/abstract.tex
\begin{abstract}
	Sensorless six-axis external-wrench estimation enables quadrotors to sense physical interactions without dedicated force--torque sensors, providing a signal for collision detection and disturbance rejection.
	Actuator mismatch and aerodynamic model errors can mimic external loads, and unconstrained learned residuals can absorb genuine loads.
	We introduce WARP (Wrench Attribution via Residual Physics) to reduce vehicle-model bias and preserve sensitivity to external loads. Its physically structured internal-wrench model combines shared inflow, geometry-constrained per-rotor effectiveness, and motion-dependent aerodynamic wrench corrections.
	We jointly identify the model and calibration parameters from unloaded flights using a six-axis inverse-dynamics balance loss. An error-state Kalman filter uses the frozen model to estimate external force and moment.
	In software-in-the-loop simulations, WARP estimates sustained loads with near-unit response slopes (0.940--1.001) across all six axes and yields lower per-axis root-mean-square errors (RMSEs) than a monolithic residual model with the same observer and a matched training budget.
	In separate sensor-referenced real-flight trials, vector RMSE averaged across recordings is $0.525\,\mathrm{N}$ for force and $0.0969\,\mathrm{N\,m}$ for moment at nominal synchronization, corresponding to reductions of 26.1\% and 19.0\% relative to our implementation of NeMO.
\end{abstract}

%% file: sections/introduction.tex
\section{Introduction}
\label{sec:intro}

Forces and moments from wind and contact can alter a quadrotor's trajectory and attitude during tasks such as close-range inspection and aerial manipulation.
Estimating these loads supports collision detection, control during contact, payload monitoring, disturbance rejection, and wind-aware autonomy.
Moment estimates help characterize off-center contacts and asymmetric payloads, whose effects depend on where the load acts relative to the center of mass.
On small quadrotors, estimating these loads without a dedicated force--torque sensor preserves payload capacity and simplifies the integration of onboard sensing hardware.

The sensing task is to estimate the six-axis external wrench from onboard motion measurements and rotor telemetry.
The measured motion reflects the combined effect of vehicle-generated and external loads, making their individual contributions difficult to distinguish. For example, an off-center payload and an unmodeled imbalance in rotor thrust can produce similar roll responses. Sustained loads from wind or contact can resemble persistent model errors.

\input{figures/flight_figure}

Model-based six-axis observers inherit errors in the vehicle model \cite{tomic2017external,mckinnon2016unscented,yin2023errorstate}.
VIMO and VID-Fusion mainly estimate three-dimensional force, while learned residual models improve dynamics prediction and state estimation \cite{nisar2019vimo,ding2021vidfusion,bauersfeld2021neurobem,cioffi2023hdvio,cioffi2025hdvio2}.
NeMO combines learned dynamics with a six-axis observer, but does not divide the learned residual into physical mechanisms \cite{alharbat2025external}.
A flexible residual model can therefore improve prediction by absorbing a payload, contact, or aerodynamic disturbance.
Training on nominal flights reduces this risk but does not control residual attribution after deployment.
Wrench estimation needs a model that reduces internal bias without absorbing external loads.
For wrench sensing, a better predictor can therefore be a worse sensor.

We introduce WARP (Wrench Attribution via Residual Physics), which assigns different inputs and allowable wrench corrections to propulsion and aerodynamics.
Shared inflow and per-rotor effectiveness adjust thrust, and rotor geometry fixes the associated roll and pitch moments.
The horizontal aerodynamic force and aerodynamic moment corrections depend only on motion and vanish at rest.
This structure limits the ways that load-induced changes in motion and rotor speeds can enter the internal wrench prediction.
We jointly fit the corrections and physical calibration parameters using the six-axis wrench balance on unloaded flights, with separate unloaded flights for checkpoint selection.
An error-state Kalman filter (ESKF) uses the frozen model to estimate the remaining external force and moment.

In software-in-the-loop (SITL) flights with rotor mismatch, WARP's response slopes ranged from 0.940 to 1.001 across the six individually loaded axes.
Sustained roll and pitch moment slopes were 1.001 and 0.978, compared with 0.643 and 0.648 for a monolithic residual model using the same ESKF.
In separate sensor-referenced real-flight trials, vector RMSE averaged across recordings was $0.525\,\mathrm{N}$ for force and $0.0969\,\mathrm{N\,m}$ for moment at nominal synchronization, reductions of 10.3\% and 43.6\% relative to the monolithic baseline.
The localized-wind test (Fig.~\ref{fig:eyecatcher}) also showed consistent spatial patterns in estimated horizontal force across laps.

The contributions of this work are summarized as follows:
\begin{itemize}
	\item We formulate learned wrench estimation around a residual-attribution objective: reducing repeatable vehicle-model error without absorbing external loads.

	\item We develop a mechanism-structured internal-wrench model with an attribution-aware identification procedure and embed the frozen model in an ESKF for six-axis wrench estimation.

	\item We evaluate internal-mismatch compensation and external-wrench preservation in SITL, and develop an onboard six-axis sensor setup for quantitative real-flight validation of force and moment estimation. We will publicly release the datasets and evaluation code.
\end{itemize}

%% file: figures/flight_figure.tex
\begin{figure}[t!]
	\centering
	\includegraphics[width=1.1\columnwidth]{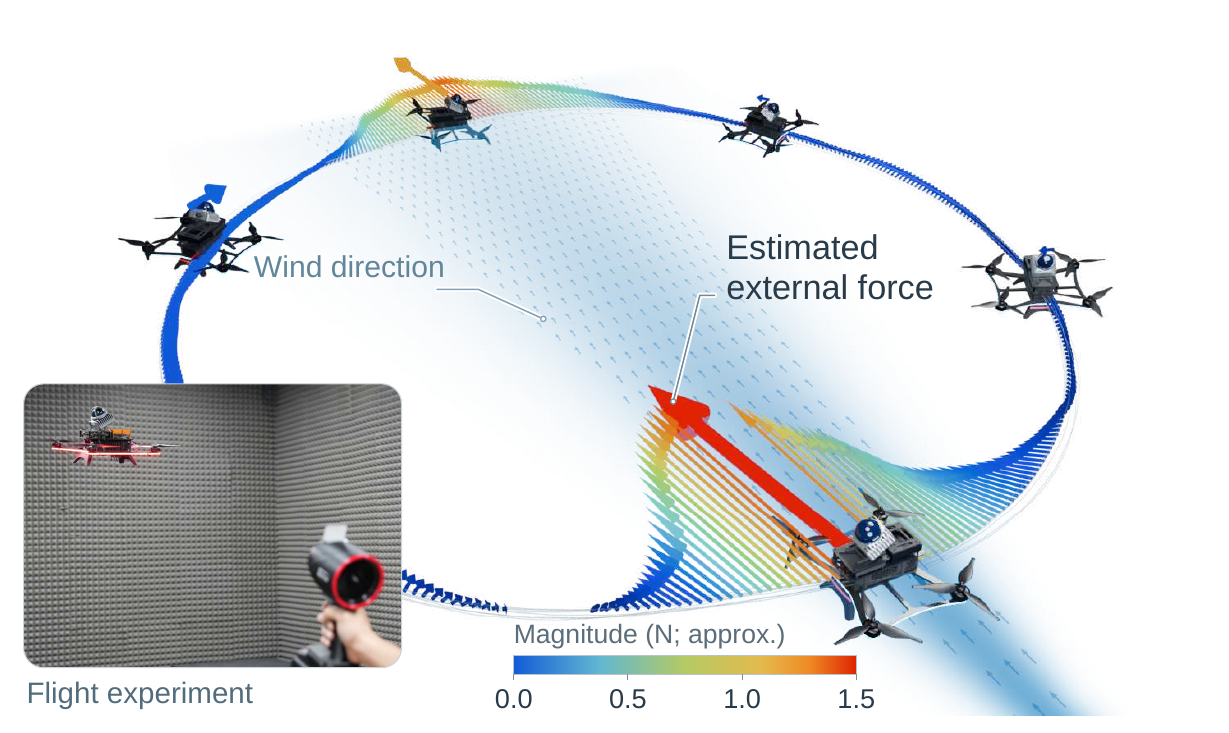}
	\caption{\textbf{External-force estimation in localized airflow.}
		Estimated external forces are visualized along the quadrotor trajectory.
		Arrow directions indicate the estimated force directions, while colors
		encode their magnitudes.
	}

	\vspace{-0.5cm}
	\label{fig:eyecatcher}
\end{figure}

%% file: sections/related_work.tex
\section{Related Work}
\label{sec:related_work}

\subsection{Sensorless External-Wrench Estimation}
\label{sec:external_wrench_related}

Sensorless wrench estimators use vehicle motion and actuation to infer external loads without a force--torque sensor.
Model-based observers and filters have been used for physical interaction, collision detection, and six-axis wrench estimation \cite{tomic2017external,mckinnon2016unscented,sun2022variational,yin2023errorstate}.
These methods provide six-axis estimates, but their output also contains errors in the thrust, moment, inertia, actuator, and aerodynamic models.
Thus, changing the observer alone does not solve the separation between external load and internal model error.

Several methods separate specific disturbance sources.
Wind has been estimated from aerodynamic power and wrench models; other systems separate contact and aerodynamic loads or combine airflow, drag, and interaction sensing \cite{tomic2016flying,tomic2020scafe,tagliabue2020touch}.
These methods show the value of physical structure for wind estimation and contact--aerodynamic separation.
Our goal is to estimate a general external wrench after compensating repeatable vehicle-model error, without decomposing it into wind and contact contributions.

Dynamics models have also been added to visual--inertial estimation.
VIMO and VID-Fusion combine motion, IMU, and actuator data to estimate external force \cite{nisar2019vimo,ding2021vidfusion}.
HDVIO uses a temporal residual-force model \cite{cioffi2023hdvio}.
HDVIO2.0 learns both residual force and residual torque for six-DoF motion prediction, but its external disturbance output is still a three-dimensional force \cite{cioffi2025hdvio2}.
In contrast, we estimate both external force and external moment.
The learned torque in our method belongs to the internal vehicle model; the remaining external moment is estimated by the ESKF.

\subsection{Quadrotor Dynamics Learning and Residual Attribution}
\label{sec:dynamics_attribution_related}

Accurate wrench estimation requires an accurate internal-wrench model.
Analytical and gray-box models describe rotor thrust, inflow, drag, motor dynamics, and inertial parameters; flight-data and visual--inertial methods identify such parameters online or offline \cite{faessler2018drag,burri2018framework,sun2019quadrotor,chen2022mavsysid}.
These models are interpretable, but unmodeled effects still enter the external-wrench estimate.

Learned models can represent more complex effects.
NeuroBEM combines a rotor model with learned residual force and torque \cite{bauersfeld2021neurobem}.
Residual-learning approaches have improved aerodynamic modeling and flight control \cite{torrente2021datadriven,oconnell2022neuralfly}.
For control, it is useful to learn or reject all repeatable errors.
For wrench sensing, this can be harmful: a payload, steady contact, or wind may also be repeatable.
A model can therefore reduce prediction error while absorbing the external load that should be estimated.

Dai et al. directly learn external wrench from simulated labeled data \cite{dai2019learning}.
NeMO is closer to our work: it learns residual dynamics from simulated trajectories without external wrenches to support six-axis external-wrench estimation \cite{alharbat2025external}.
However, its learned residual is not divided into physical mechanisms.
Our model uses separate branches for shared inflow, bounded per-rotor effectiveness, horizontal aerodynamic force, and aerodynamic moment.
The branches use different inputs and output channels.
Rotor corrections also follow the known rotor-arm geometry, and aerodynamic corrections are zero at rest.
The model is trained on clean flights and then frozen, so the network never directly outputs the external wrench.

Rotor-effectiveness estimation is also studied for fault detection and isolation \cite{strack2023effectiveness}.
We do not target online fault isolation.
Instead, we learn repeatable rotor differences as internal effects and leave new external forces and moments to the ESKF.
The main difference of our work is therefore the structured attribution of the residual, together with six-axis external-wrench estimation and direct tests of whether applied external loads are preserved.

%% file: sections/preliminaries.tex
\begin{figure*}[t]
	\centering
    \vspace*{10pt}
	\includegraphics[width=\textwidth]{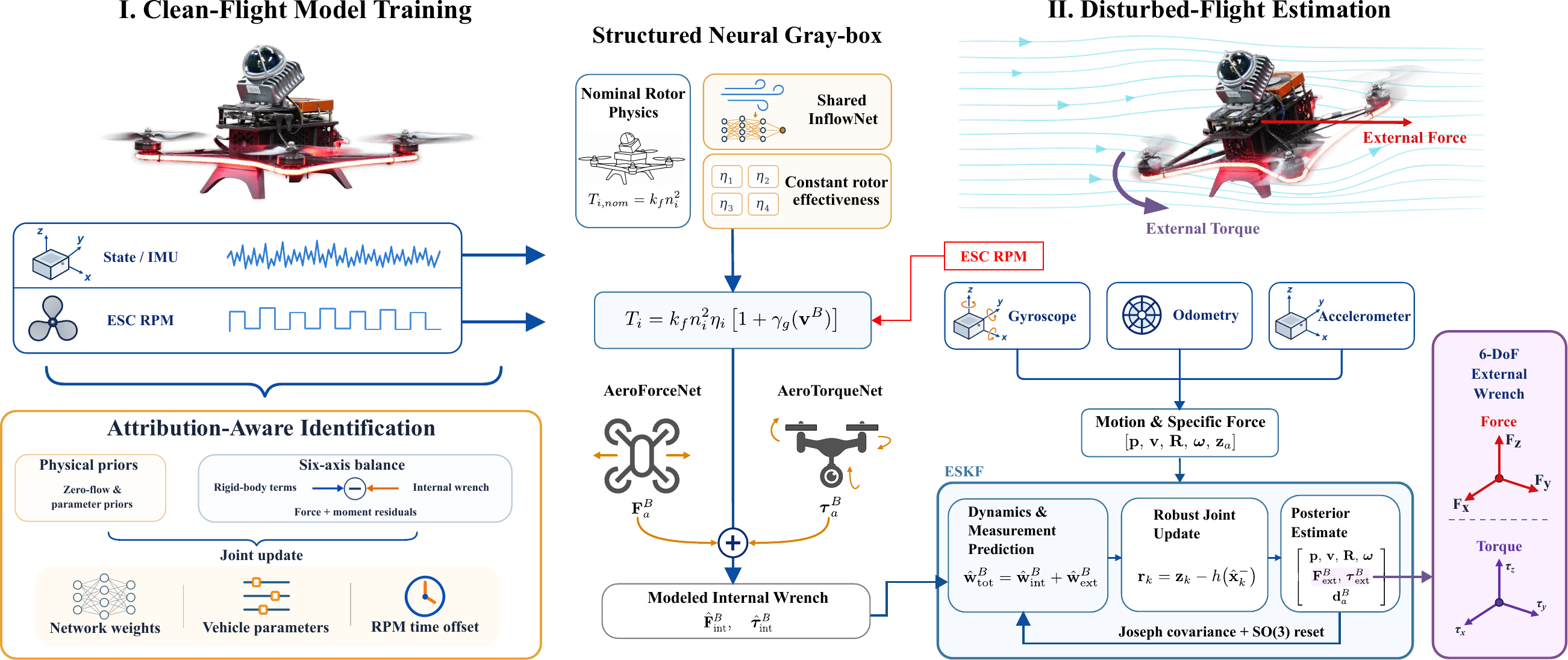}
	\caption{
		\textbf{Joint identification and external-wrench estimation.}
		Unloaded flights jointly identify bounded rotor effectiveness, shared inflow, horizontal aerodynamic force, aerodynamic moment, and selected physical and timing parameters through a six-axis inverse-dynamics balance loss.
		Separate unloaded validation data select the model checkpoint.
		The frozen internal model supplies force and moment to the ESKF with world-stationary-force and body-random-walk-moment priors, a first-order Gauss--Markov acceleration-discrepancy state, and robust specific-force updates.
		Odometry, angular rate, and accelerometer specific force provide the measurements.
		ESC RPM and its derivative enter the frozen model for propagation and specific-force prediction.
	}
	\label{fig:method_overview}
\end{figure*}

\begin{table*}[t]
	\caption{Internal-wrench branches and attribution constraints.}
	\label{tab:branch_constraints}
	\centering
	\footnotesize
	\setlength{\tabcolsep}{3pt}
	\begin{tabular*}{\textwidth}{@{\extracolsep{\fill}}lllllc@{}}
		\toprule
		Branch & Physical role & Available inputs & Allowed correction & Equilibrium / prior & RPM-blind \\
		\midrule
		$\gamma_g$ & shared inflow & \revadd{$v_z^B,\phi_h$} & shared thrust scale, $|\gamma_g|\leq0.5$ & soft zero-flow anchor & yes \\
		\revadd{$\eta_i$} & rotor effectiveness & \makecell[l]{one constant coefficient\\per rotor} & \revadd{axial scale, $|\eta_i-1|\leq0.2$} & coefficient prior & yes \\
		$\mathbf{F}_a^B$ & horizontal aerodynamics & $\mathbf{v}^B,\boldsymbol{\omega}^B$ & bounded $(F_x,F_y)$ & exactly zero at zero motion & yes \\
		$\boldsymbol{\tau}_a^B$ & aerodynamic moment & $\boldsymbol{\omega}^B,\mathbf v_{xy}^B,\omega_z^B\mathbf v_{xy}^B$ & bounded $(\tau_x,\tau_y,\tau_z)$ & exactly zero at zero motion & yes \\
		\bottomrule
	\end{tabular*}
\end{table*}

\section{Preliminaries}
\label{sec:preliminaries}

Let $\mathcal{F}_{W}$ be a z-up inertial frame and $\mathcal{F}_{B}$ a forward--left--up body frame centered at the vehicle center of mass.
The rotation $\mathbf{R}=\mathbf{R}_{B}^{W}\in\mathrm{SO}(3)$ maps body vectors to the world frame; $m$, $\mathbf{J}$, and $\mathbf{g}^{W}$ denote mass, body inertia, and gravity.
For any $\mathbf{z}$, $[\mathbf{z}]_{\times}\mathbf{a}=\mathbf{z}\times\mathbf{a}$.
\revadd{We stack each force--moment pair as $\mathbf W^B=[(\mathbf F^B)^\top\;(\boldsymbol\tau^B)^\top]^\top$. The rigid-body kinematics and inverse dynamics are}
{
\begin{align}
	\dot{\mathbf{p}}^{W}
	 & =\mathbf{v}^{W},
	\qquad
	\dot{\mathbf{R}}=\mathbf{R}[\boldsymbol{\omega}^{B}]_{\times},
	\nonumber                                                        \\
	\mathbf{F}_{\mathrm{dyn}}^{B}
	 & :=m\mathbf{R}^{\top}(\dot{\mathbf{v}}^{W}-\mathbf{g}^{W})
	=\mathbf{F}_{\mathrm{int}}^{B}+\mathbf{F}_{\mathrm{ext}}^{B},
	\nonumber                                                        \\
	\boldsymbol{\tau}_{\mathrm{dyn}}^{B}
	 & :=\mathbf{J}\dot{\boldsymbol{\omega}}^{B}
	+\boldsymbol{\omega}^{B}\times\mathbf{J}\boldsymbol{\omega}^{B}
	\nonumber                                                        \\
	 & \quad=\boldsymbol{\tau}_{\mathrm{int}}^{B}
	+\boldsymbol{\tau}_{\mathrm{ext}}^{B},
	\nonumber                                                        \\
	\mathbf{W}_{\mathrm{dyn}}^{B}
	 & =\mathbf{W}_{\mathrm{int}}^{B}+\mathbf{W}_{\mathrm{ext}}^{B}.
	\label{eq:wrench_attribution}
\end{align}
}
\revadd{Equation~\eqref{eq:wrench_attribution} gives only the sum of internal and external wrenches: assigning more of the measured wrench to the vehicle model leaves less for external-wrench estimation.
Motion alone cannot determine this split.
Let $\mathbf{W}_{\mathrm{nom}}^{B}$ be the rotor wrench obtained from \eqref{eq:complete_internal_wrench} by setting $\gamma_g=0$, $\eta_i=1$, and $\mathbf{F}_a^B=\boldsymbol{\tau}_a^B=\mathbf{0}$.
For an unrestricted six-axis learned correction $\mathcal N$ evaluated on motion and rotor telemetry, the estimated external wrench becomes}
{
\begin{equation}
	\widehat{\mathbf{W}}_{\mathrm{ext}}^{B}
	=\mathbf{W}_{\mathrm{dyn}}^{B}
	-\mathbf{W}_{\mathrm{nom}}^{B}
	-\mathcal N.
	\label{eq:unrestricted_residual_estimator}
\end{equation}
}
\revadd{Under closed-loop control, a sustained load can correlate with state and rotor actuation.
	An unrestricted network may then explain part of that load as vehicle dynamics, reducing the signal available for sensing.
	Lower prediction error therefore does not, by itself, imply a better external-wrench estimate.}

%% file: sections/methodology.tex
\section{Methodology}
\label{sec:method}

We jointly identify a structured internal-wrench model on unloaded flights. The ESKF combines its frozen predictions with motion and specific-force measurements to estimate the remaining wrench (Fig.~\ref{fig:method_overview}).

\subsection{Mechanism-Structured Internal Wrench}
\label{sec:structured_model}

\revadd{Four branches represent shared inflow $\gamma_g$, constant per-rotor effectiveness $\eta_i$, horizontal force $\mathbf F_a^B\in\mathbb R^2$, and aerodynamic moment $\boldsymbol\tau_a^B\in\mathbb R^3$ (Table~\ref{tab:branch_constraints}). Propulsive corrections follow rotor geometry; aerodynamic corrections have no rotor-speed input and vanish at zero motion.}

\revadd{Let $n_i$ be the compensated rotor speed, $\mathbf r_i^B$ the center-of-mass-to-rotor vector, $s_i\in\{-1,1\}$ the reaction-yaw sign, and $\mathbf e_3=[0,0,1]^\top$. With body velocity $\mathbf v^B=\mathbf R^\top\mathbf v^W$, the internal wrench is}
\begin{align}
    T_i & =k_fn_i^2\eta_i[1+\gamma_g(\mathbf v^B)],\nonumber \\
    \mathbf F_{\mathrm{int}}^B
        & =\mathbf e_3\sum_iT_i+
    \begin{bmatrix}\mathbf F_a^B(\mathbf v^B,\boldsymbol\omega^B)\\0\end{bmatrix},\nonumber \\
    \boldsymbol\tau_{\mathrm{int}}^B
        & =\sum_i\mathbf r_i^B\times(\mathbf e_3T_i)
    +\mathbf e_3k_m\sum_i s_in_i^2\nonumber \\
        & \quad+\mathbf e_3I_p\sum_i s_i\dot\nu_i
    +\boldsymbol\tau_a^B(\boldsymbol\omega^B,\mathbf v_{xy}^B).
    \label{eq:complete_internal_wrench}
\end{align}
\revadd{Here $\nu_i$ is preprocessed rotor speed in RPM, and $\dot\nu_i$ is its numerical derivative in RPM/s. The thrust, reaction-torque, and rotor-inertia coefficients $k_f$, $k_m$, and $I_p$ are defined for this speed convention. The model omits an explicit rotor gyroscopic term, an approximation that may be limiting during rapid body rotation with appreciable net rotor angular momentum. The horizontal-force branch is embedded with zero axial component.}

\revadd{Rotor geometry couples each thrust correction to its moment: $(\Delta F_z,\Delta\tau_x,\Delta\tau_y)=(1,r_{iy},-r_{ix})\Delta T_i$, with $r_{ix},r_{iy}$ the body-frame rotor-arm components. Effectiveness and shared inflow preserve this per-rotor coupling and generate no horizontal force. They do not scale reaction-yaw torque, which retains its own coefficient $k_m$.}

\revadd{Each rotor has one speed-independent effectiveness coefficient, parameterized as}
{
\begin{equation}
    \eta_i=1+0.2\tanh\!\left(\frac{a_i}{0.2}\right).
    \label{eq:rotor_effectiveness}
\end{equation}
}
\revadd{The four trainable coefficients $a_i$ allow both collective thrust-scale error and rotor differences, with $|\eta_i-1|\leq0.2$ and no sum-to-zero constraint. Shared inflow is bounded by $|\gamma_g|\leq0.5$ and uses vertical velocity $v_z^B$ and the dimensionless horizontal-speed feature}
{
\begin{equation}
    \phi_h=\sqrt{\|\mathbf v_{xy}^B\|^2/s_h^2+\epsilon^2}-\epsilon,
    \label{eq:soft_horizontal_norm}
\end{equation}
}
\revadd{where $s_h$ is the horizontal-speed normalization and $\epsilon>0$ smooths the norm near zero.}

\revadd{The force network takes $(\mathbf v^B,\boldsymbol\omega^B)$. The moment network takes $(\boldsymbol\omega^B,\mathbf v_{xy}^B)$ together with the derived feature $\omega_z^B\mathbf v_{xy}^B$. The aerodynamic inputs use ground velocity rather than wind-relative flow. RMS scaling from fitting flights and smooth clipping preserve zero input at rest. Subtracting each aerodynamic network's zero-input output before gain scaling and saturation enforces}
\begin{equation}
    \mathbf F_a^B(\mathbf0,\mathbf0)=\mathbf0,\qquad
    \boldsymbol\tau_a^B(\mathbf0,\mathbf0)=\mathbf0.
    \label{eq:aerodynamic_equilibrium}
\end{equation}
At fixed measured motion, an internal-wrench prediction error enters the inverse-dynamics external-wrench residual with opposite sign. The branch constraints limit how changes in motion and rotor actuation affect this residual. We evaluate load preservation under these constraints experimentally.

\revadd{For implementation, all three networks have three 96-unit GELU hidden layers, inputs normalized using fitting-flight statistics and smoothly clipped, trainable output gains initialized at zero, and smoothly saturated outputs. A signed calibration parameter $\tau_{\mathrm{esc}}$ compensates rotor speed to first order.}
\begin{equation}
    n_i=\nu_i-\tau_{\mathrm{esc}}\dot\nu_i.
    \label{eq:rotor_time_compensation}
\end{equation}
The thrust and reaction-torque terms use $n_i^2$, and the rotor inertia term uses $\dot\nu_i$ from preprocessing. The fitted $\tau_{\mathrm{esc}}$ was $+11.68\,\mathrm{ms}$ in SITL and $-12.58\,\mathrm{ms}$ on the instrumented aircraft, whose RPM preprocessing also shifts the speed series by $40\,\mathrm{ms}$ before differentiation.

\subsection{Joint Self-Supervised Identification}
\label{sec:identification}

\revadd{Unloaded flights identify the constrained corrections without external-wrench labels. With no intentionally applied payload, contact, or wind, and nominal aerodynamics assigned to the internal model, $\mathbf W_{\mathrm{ext}}^B\approx\mathbf0$. Let $\theta$ collect all trainable parameters. Center-of-mass specific force $\mathbf a_{\mathrm{com}}^B$ gives the balance residual}
\begin{equation}
    \mathbf r_\theta(t)=\begin{bmatrix}
        m\mathbf a_{\mathrm{com}}^B-\mathbf F_{\mathrm{int}}^B \\
        \mathbf J\dot{\boldsymbol\omega}^B+
        \boldsymbol\omega^B\times\mathbf J\boldsymbol\omega^B
        -\boldsymbol\tau_{\mathrm{int}}^B
    \end{bmatrix}.
    \label{eq:balance_loss}
\end{equation}
\revadd{Calibration refers specific force to the center of mass; central differencing of preprocessed gyro gives angular acceleration. We fix $m,k_f,\mathbf r_i^B,J_{zz}$ and jointly calibrate $J_{xx},J_{yy},k_m,I_p$ using log-scale corrections to preserve positivity, together with signed $\tau_{\mathrm{esc}}$. Identification and filtering use the same differentiable wrench function.}

\revadd{To reduce constant calibration offsets, we center horizontal-force and moment training residuals on each flight's certified initial hover. Vertical force retains the absolute balance that constrains thrust scale through the weighed mass:}
{
\begin{equation}
    \mathbf e_{\theta,\ell}(t)=\mathcal H_{5\mathrm{Hz}}\!\left\{
    \mathbf r_{\theta,\ell}(t)-
    \mathbf M_h\overline{\mathbf r}_{\theta,\ell}^{\,h}\right\},
    \label{eq:training_tare}
\end{equation}
}
\revadd{The overbar denotes the hover mean, $\mathbf M_h=\operatorname{diag}(1,1,0,1,1,1)$, and subtraction is omitted without certified hover. The operator $\mathcal H_{5\mathrm{Hz}}$ is a fourth-order Butterworth low-pass response. Centering applies only to training; wrench outputs receive no offset subtraction.}

\revadd{Force and moment errors are balanced by $\mathbf D=\operatorname{diag}(s_F\mathbf I_3,s_\tau\mathbf I_3)$, with $s_F=1\,\mathrm N$ and $s_\tau=0.1\,\mathrm{N\,m}$. The data objective is}
{
\begin{equation}
    \mathcal L_{\mathrm{bal}}=
    \frac{1}{6N}\sum_\ell\sum_{t\in\mathcal I_\ell}
    \|\mathbf D^{-1}\mathbf e_{\theta,\ell}(t)\|_2^2,
    \label{eq:joint_data_loss}
\end{equation}
}
where $\mathcal I_\ell$ excludes invalid samples and the first and last second, and $N=\sum_\ell|\mathcal I_\ell|$.

\revadd{All branches and calibration parameters are optimized together, with physical priors regularizing their competition:}
{
\begin{align}
    \mathcal L & =\mathcal L_{\mathrm{bal}}
    +\lambda_g\gamma_g(\mathbf0)^2
    +\lambda_a\mathcal R_{\mathrm{pass}}\nonumber \\
               & \quad+\frac{\lambda_\eta}{4}\sum_i a_i^2
    +\lambda_w\sum_j\|\mathbf U_j\|_F^2
    +\lambda_c\|\boldsymbol\xi_c\|_2^2.
    \label{eq:joint_training_loss}
\end{align}
}
\revadd{The $\lambda$ terms are nonnegative regularization weights. The soft inflow anchor ($\lambda_g=0.01$) and effectiveness prior select a regularized split of collective thrust; balance data alone need not uniquely identify these mechanisms. Here $\mathbf U_j$ are the network weight matrices, excluding biases, and $\boldsymbol\xi_c$ contains the four dimensionless log-scale calibration parameters. The aerodynamic penalty discourages positive horizontal power on the zero-angular-rate slice:}
\begin{equation}
    \mathcal R_{\mathrm{pass}}=
    \operatorname{mean}_{\ell,t\in\mathcal I_\ell}
    \operatorname{ReLU}\!\left(
    \frac{(\mathbf v_{xy}^B)^\top
    \mathbf F_a^B(\mathbf v^B,\mathbf0)}{s_hs_{F,a}}\right),
    \label{eq:joint_passivity}
\end{equation}
\revadd{where $s_{F,a}$ is the aerodynamic-force output normalization. This is a soft penalty on that slice, not a global passivity constraint.}

\revadd{A single full-batch Adam optimizer updates all parameters for 1,500 steps, with learning-rate warmup, cosine decay, and global gradient clipping. Separate unloaded validation selects the checkpoint by $\mathcal L_{\mathrm{bal}}$. Loading and held-out test flights are excluded from normalization, fitting, and checkpoint selection. The selected model and calibrated parameters are then frozen.}

\subsection{\texorpdfstring{\revadd{External-Wrench Estimation}}{External-Wrench Estimation}}
\label{sec:method_eskf}

\revadd{The ESKF estimates the wrench left unexplained by the frozen model. External force affects both motion and specific force; a discrepancy state $\mathbf d_a^B$ instead explains correlated accelerometer error only. Odometry provides the complementary motion constraint. The nominal state is}

{
\begin{equation}
    \mathcal X=(\mathbf p^W,\mathbf v^W,\mathbf R,
    \boldsymbol\omega^B,\mathbf F_{\mathrm{ext}}^B,
    \boldsymbol\tau_{\mathrm{ext}}^B,\mathbf d_a^B).
    \label{eq:method_eskf_state}
\end{equation}
}
\revadd{Its local error has 21 components: position and velocity errors are in the world frame, and the remaining vector errors are in the body frame. Attitude uses $\mathbf R_{\mathrm{true}}=\mathbf R\operatorname{Exp}(\delta\boldsymbol\theta)$. The discrepancy has acceleration units; rigid-body propagation uses \eqref{eq:wrench_attribution} without it.}

\revadd{Force and moment use different temporal priors: force is locally stationary in the world frame, while moment follows a body-frame random walk. In body coordinates,}
\begin{align}
    \dot{\mathbf F}_{\mathrm{ext}}^B
        & =-\boldsymbol\omega^B\times\mathbf F_{\mathrm{ext}}^B+\mathbf w_f,
    \nonumber\\
    \dot{\boldsymbol\tau}_{\mathrm{ext}}^B & =\mathbf w_\tau.
    \label{eq:method_wrench_prior}
\end{align}
\revadd{Here $\mathbf w_f$ and $\mathbf w_\tau$ are process noises. Without noise, $d(\mathbf R\mathbf F_{\mathrm{ext}}^B)/dt=\mathbf0$. No contact point or force--moment coupling is imposed.}

\revadd{The discrepancy instead follows a zero-mean first-order Gauss--Markov prior:}
\begin{equation}
    \dot{\mathbf d}_a^B=-\boldsymbol\Lambda_a\mathbf d_a^B+
    \mathbf w_d,\qquad
    \boldsymbol\Lambda_a=\operatorname{diag}(\lambda_1,\lambda_2,\lambda_3),
    \quad\lambda_j>0.
    \label{eq:eskf_discrepancy_process}
\end{equation}
\revadd{Here $\mathbf w_d$ is process noise and $\mathbf C_a=\operatorname{diag}(c_1,c_2,c_3)$ is the stationary covariance. Its exact discrete transition and process covariance over $\Delta t$ are}
{
\begin{equation}
    \mathbf A_a=e^{-\boldsymbol\Lambda_a\Delta t},\qquad
    \mathbf Q_a=\mathbf C_a-\mathbf A_a\mathbf C_a\mathbf A_a^\top.
    \label{eq:eskf_discrepancy_discrete}
\end{equation}
}
\revadd{Unloaded IMU--kinematic acceleration discrepancies provide lagged second moments without mean subtraction. Their covariance interpretation assumes zero-mean discrepancy; persistent offsets can bias the fitted variance and correlation time. For each axis $j$, we fit $c_j\rho_j^{|h|}+\sigma_{a,j}^2\mathbf1_{h=0}$ over lags $h=0,\ldots,50$ at $100\,\mathrm{Hz}$, where $\rho_j=e^{-\lambda_j\Delta t}$. These fits determine $\mathbf C_a$, $\boldsymbol\Lambda_a$, and the diagonal white accelerometer covariance $\mathbf R_a$ with entries $\sigma_{a,j}^2$. The discrepancy is initialized at zero with covariance $\mathbf C_a$.}

\revadd{Position, velocity, attitude, and angular-rate observations provide twelve motion-residual components. Three center-of-mass specific-force components complete the measurement model:}
{
\begin{equation}
    \mathbf a_{\mathrm{com}}^B=
    \frac{\mathbf F_{\mathrm{int}}^B+\mathbf F_{\mathrm{ext}}^B}{m}
    +\mathbf d_a^B+\mathbf n_a,
    \quad\mathbf n_a\sim\mathcal N(\mathbf0,\mathbf R_a).
    \label{eq:eskf_specific_force}
\end{equation}
}
\revadd{Odometry velocity changes constrain the force driving rigid-body acceleration, while $\mathbf d_a^B$ changes only the predicted accelerometer observation. This accommodates correlated accelerometer error while retaining a motion-based external-force constraint.}

\revadd{The 15-dimensional innovation stacks motion residual $\mathbf r_{o,k}$ and specific-force residual $\mathbf r_{a,k}$, with attitude residual $\operatorname{Log}((\mathbf R_k^-)^\top\mathbf R_{\mathrm{odo},k})$. The block-diagonal nominal measurement-noise covariance $\operatorname{blkdiag}(\mathbf R_o,\mathbf R_a)$ neglects possible correlations from shared IMU inputs. The discrepancy prior regularizes separation from external force, which still depends on motion and odometry quality.}

\revadd{Acceleration outliers are assessed after conditioning on the motion residual. With predicted error covariance $\mathbf P_k^-$ and measurement Jacobian $\mathbf H_k$, partition the nominal innovation covariance into motion ($o$) and acceleration ($a$) blocks:}
{
\begin{align}
    \mathbf S_k^0 & =\mathbf H_k\mathbf P_k^-\mathbf H_k^\top+
    \operatorname{blkdiag}(\mathbf R_o,\mathbf R_a),\nonumber\\
    \widetilde{\mathbf r}_{a,k} & =\mathbf r_{a,k}
    -\mathbf S_{ao,k}^0(\mathbf S_{oo,k}^0)^{-1}\mathbf r_{o,k},\nonumber\\
    \widetilde{\mathbf S}_{a,k} & =\mathbf S_{aa,k}^0
    -\mathbf S_{ao,k}^0(\mathbf S_{oo,k}^0)^{-1}\mathbf S_{oa,k}^0,\nonumber\\
    \zeta_k & =\widetilde{\mathbf r}_{a,k}^\top
    \widetilde{\mathbf S}_{a,k}^{-1}\widetilde{\mathbf r}_{a,k},\nonumber\\
    \kappa_k & =\max\!\left\{1,\frac{4+\zeta_k}{7}\right\},\qquad
    \mathbf R_k^{\mathrm{eff}}=
    \operatorname{blkdiag}(\mathbf R_o,\kappa_k\mathbf R_a).
    \label{eq:eskf_robust_weight}
\end{align}
}
\revadd{The squared Mahalanobis residual $\zeta_k$ controls one-pass accelerometer covariance inflation, with fixed robustness parameter $4$ and dimension $3$. The motion-noise block is unchanged; this is not an exact Student-$t$ posterior update.}

\revadd{Motion and wrench priors use RK4; the discrepancy uses \eqref{eq:eskf_discrepancy_discrete}. Force-noise increments of $0.00125\,\mathrm{N^2}$ per $10\,\mathrm{ms}$ are integrated through position and velocity with their force cross-covariances. Automatic differentiation supplies local error-state Jacobians, including the frozen model. Standard ESKF prediction and one joint update use $\mathbf R_k^{\mathrm{eff}}$ in the gain and Joseph covariance. Vector corrections are additive; attitude is right-injected, followed by zeroing the error mean and the corresponding right-Jacobian covariance reset~\cite{sola2017quaternion}. Covariance is locally approximated conditional on the inflation factor.}

\revadd{The ESKF recursion is causal given preprocessed inputs, without feedback to odometry. Discrepancy statistics use unloaded data; observer settings were selected during wind development and then frozen across platforms. The offline $5\,\mathrm{Hz}$ evaluation filter applies to SITL RMSE scoring. Timing measures estimator computation rather than end-to-end latency.}

%% file: sections/experiments.tex
\section{Experiments}
\label{sec:experiments}
\providecommand{\expplaceholder}[1]{#1}

We evaluate background wrench and load recovery in SITL (RQ1), sensor-referenced force and moment accuracy in real flight (RQ2), and localized-wind response and onboard computation cost (RQ3).

\subsection{Evaluation Protocol}
\label{sec:evaluation_protocol}

\revadd{Models are fitted and selected on clean flights, then frozen; loading and held-out test data are excluded. The architecture is shared across platforms, with platform-specific nominal parameters, preprocessing, fit-split statistics, and separately trained weights. One model serves all instrumented-aircraft force and moment recordings; nominal-hover and wind trials use another. Methods share the recorded motion and RPM streams, scoring references, and validity masks. Offline replay uses simulator states in SITL and LIO/IMU/RPM inputs in real flight. Motion capture aids reference synchronization. WARP and the matched Monolithic MLP use the same frozen ESKF and noise settings of Sec.~\ref{sec:method_eskf}. Residual OFF retains the original ESKF.}

\revadd{Our NeMO implementation~\cite{alharbat2025external} uses two independent residual networks with 64-unit ReLU hidden layers, multistep RK4 state-prediction training, and its native momentum observer with gain $10\,\mathrm{s^{-1}}$. It shares the clean fit/validation splits without load supervision. At $100\,\mathrm{Hz}$, clean validation selects prediction horizons of $200\,\mathrm{ms}$ for SITL and $100\,\mathrm{ms}$ for both real-aircraft models. Learning rates are $10^{-3}$, except $3\times10^{-3}$ for the instrumented aircraft.}

\subsection{\texorpdfstring{\revadd{Static-Load Statistics and Method Comparison (RQ1)}}{Static-Load Statistics and Method Comparison (RQ1)}}
\label{sec:exp_sitl}
\label{sec:exp_internal_bias}

\revadd{SITL provides known loads without reference-sensor uncertainty. Rotor thrust-coefficient offsets of $[+5,-3,-2,0]\%$ in front-right, back-left, back-right, and front-left order introduce repeatable mismatch during identification and testing.}

\revadd{The 36 clean flights span figure-eight, ellipse, Lissajous, rosette, slalom, and chirp trajectories, each contributing four fitting, one validation, and one holdout flight (24/6/6 split). Ours and Monolithic share these splits, six-axis balance-data loss, physical-parameter calibration freedom, $5\,\mathrm{Hz}$ training bandwidth, and 1,500 full-batch Adam updates; clean validation loss selects both checkpoints. Monolithic has two spectrally normalized MLP heads with three 96-unit GELU hidden layers, taking body velocity, angular rate, and 16 rotor-speed samples spanning $100\,\mathrm{ms}$. This tests structured identification under a matched budget and observer, rather than topology alone or each model's best achievable accuracy.}

\subsubsection{Controlled loading}
\revadd{Identified rotor-efficiency offsets are $[+3.681,-3.736,-2.603,-1.025]\%$, with $0.921$-percentage-point MAE. Across five independently restarted no-load flights at $5\,\mathrm{Hz}$ evaluation bandwidth, mean per-flight apparent-force vector RMS is $0.1217$, $0.3477$, $0.3057$, and $0.5557\,\mathrm{N}$ for Ours, Monolithic, NeMO, and Residual OFF. Corresponding moment RMS values are $0.005468$, $0.010129$, $0.002133$, and $0.047068\,\mathrm{N\,m}$; NeMO has the lowest clean-flight moment output.}

\revadd{On these recordings, non-overlapping $100\,\mathrm{ms}$ zero-load model rollouts without measurement updates give mean per-flight velocity-vector RMSEs of $0.00464$, $0.02082$, $0.02097$, and $0.03916\,\mathrm{m\,s^{-1}}$ in the same method order. Angular-rate-vector RMSEs are $0.05095$, $0.14006$, $0.03336$, and $0.62425\,\mathrm{rad\,s^{-1}}$. NeMO's lower unloaded angular-rate error motivates evaluating external-load recovery separately.}

We then apply signed force and moment levels with the internal models frozen.
The repeated-loading campaign comprises five planned independently restarted $110\,\mathrm{s}$ figure-eight flights per loading axis, with fixed yaw.
Two acquisitions fail the $20\,\mathrm{ms}$ gate between ground-truth odometry and the nearest IMU timestamp in the active interval, leaving 28 loaded flights.
Each flight contains force levels $\pm\{0.25,0.5,1,1.5\}\,\mathrm{N}$ or moment levels $\pm\{0.015,0.03,0.06,0.09\}\,\mathrm{N\,m}$, with varied loading schedules and simulator-sensor seeds.
For RMSE, we apply the same $5\,\mathrm{Hz}$ zero-phase low-pass filter to predictions and references at $100\,\mathrm{Hz}$. Each flight is scored on the loaded world-frame axis over nonzero injection samples, including transitions, after excluding the first $1\,\mathrm{s}$ and last $50\,\mathrm{ms}$.

\begin{table}[t]
    \centering
    \vspace*{10pt}
    \caption{Loaded-axis RMSE in repeated SITL flights (world frame).}
    \label{tab:sitl_repeated_rmse}
    \begingroup
    \small
    \setlength{\tabcolsep}{0.75pt}
    \begin{tabular*}{\columnwidth}{@{\extracolsep{\fill}}lrrr@{}}
        \toprule
        Axis (unit) & Monolithic & NeMO & Ours \\
        \midrule
        $F_x$ (N) & $0.2696\pm0.0186$ & $0.1907\pm0.0062$ & $\mathbf{0.1392\pm0.0113}$ \\
        $F_y$ (N) & $0.1825\pm0.0115$ & $0.1951\pm0.0098$ & $\mathbf{0.1288\pm0.0077}$ \\
        $F_z$ (N) & $0.2263\pm0.0172$ & $0.2974\pm0.0390$ & $\mathbf{0.0961\pm0.0038}$ \\
        $\tau_x$ (mN\,m) & $20.86\pm0.84$ & $44.65\pm0.07$ & $\mathbf{4.51\pm0.51}$ \\
        $\tau_y$ (mN\,m) & $21.19\pm0.35$ & $38.81\pm0.45$ & $\mathbf{4.95\pm0.34}$ \\
        $\tau_z$ (mN\,m) & $6.93\pm0.20$ & $5.32\pm0.16$ & $\mathbf{4.91\pm0.13}$ \\
        \bottomrule
    \end{tabular*}
    \par\vspace{2pt}
    \parbox{\columnwidth}{\footnotesize\raggedright
        Equal-weight mean $\pm$ sample SD over flights loaded along each axis ($n=4$ for $F_x$ and $\tau_x$, $n=5$ otherwise). Models are fixed at seed 0.}
    \endgroup
\end{table}

\subsubsection{Repeated-flight results}
WARP has the lowest mean RMSE on all six loaded axes (Table~\ref{tab:sitl_repeated_rmse}), with the largest gains in vertical force and roll and pitch moments.

\begin{figure}[t]
    \centering
    \includegraphics[width=\columnwidth]{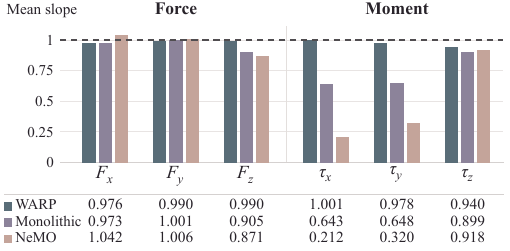}
    \caption{Mean signed-response slopes for sustained SITL loads by world-frame axis ($n=4$ for $F_x$ and $\tau_x$, $n=5$ otherwise). The dashed line marks unit response.}
    \label{fig:sitl_signed_response_slopes}
\end{figure}

For each flight, we fit a line with an intercept to signed loads and mean estimates over the final two-thirds of each nonzero plateau lasting at least $0.5\,\mathrm{s}$. Each plateau contributes one point, with both signs represented. We average flight slopes by loading axis, using the stored $100\,\mathrm{Hz}$ series without the additional RMSE filter. Fig.~\ref{fig:sitl_signed_response_slopes} shows the mean slopes for all six axes, with the largest differences between methods in roll and pitch.
WARP combines lower unloaded apparent force with near-unit sustained-load slopes. This comparison assesses the complete structured model and its priors.

\subsection{\texorpdfstring{\revadd{Irregular External Loads in Real Flight (RQ2)}}{Irregular External Loads in Real Flight (RQ2)}}
\label{sec:exp_real}
\label{sec:exp_dynamic_wrench}

\revadd{A six-axis force--torque sensor (Kunwei KWR46A) beneath a $1.583\,\mathrm{kg}$ quadrotor measures manual irregular loading during circular flight ($0.8\,\mathrm{m}$ radius, $1.6\,\mathrm{m\,s^{-1}}$). Six near-sensor rope-pull recordings evaluate force (F01--F06); six separate rod-loading recordings evaluate moment (M01--M06), because long-rod loading biased the force channels. One model, fitted to two clean flights ($338.14\,\mathrm{s}$) with separate clean validation, outputs both quantities throughout. The wrench sensor supplies references only. Accepted $100\,\mathrm{Hz}$ samples number $47{,}046$ for force and $68{,}857$ for moment ($470.46$ and $688.57\,\mathrm{s}$ of sample support).}

\label{sec:exp_rope_force}
For F01--F06, we reconstruct force timestamps from acquisition metadata and fit a clock offset and drift per recording by correlating motion-capture and IMU angular velocities ($0.3$--$8\,\mathrm{Hz}$). The fit uses lags from $20\,\mathrm{s}$ windows spaced $5\,\mathrm{s}$ apart with peak correlations of at least $0.8$ over the $10$--$60\%$ interval. Held-out angular-rate residual RMS over $65$--$95\%$ is $0.0064$--$0.0332\,\mathrm{rad\,s^{-1}}$. Force replay maps LIO to IMU time with a $+13.9\,\mathrm{ms}$ offset. Force references undergo native-rate despiking, $50/100\,\mathrm{Hz}$ notches, and $20\,\mathrm{Hz}$ zero-phase low-pass filtering. Force references use initial-baseline removal and approximate body-frame gravity correction for the independently weighed $0.133\,\mathrm{kg}$ attachment.

\label{sec:exp_rod_moment}
For M01--M06, we fit each constant clock offset by maximizing the norm of the cross-correlation between horizontal force and IMU acceleration ($1$--$8\,\mathrm{Hz}$, $500\,\mathrm{Hz}$ grid). The fit uses $10$--$55\%$ of the post-hover interval and reserves $65$--$95\%$ for a timing check. The fitted M01 offset is $9.12\,\mathrm{ms}$ below the independent motion-capture estimate.

Moment estimates and references share the body-frame axes and center-of-mass reference point. We interpolate both sets of references to the estimator's $100\,\mathrm{Hz}$ grid and score the full common valid intervals.
F04 contributes 499 accepted $100\,\mathrm{Hz}$ samples ($4.99\,\mathrm{s}$ of sample support).
No estimated output is offset, rescaled, or time-shifted to fit the reference.

VIMO-style~\cite{nisar2019vimo} and HDVIO2-style~\cite{cioffi2025hdvio2} are shared-input force-estimation adaptations.
HDVIO2-style uses $5\,\mathrm{s}$ residual smoothing and a batch force backend ($\lambda=100$), so this is an accuracy comparison rather than an equal-latency comparison.
Residual OFF removes both learned force and moment corrections while retaining nominal dynamics and the original ESKF.

\begin{table}[t]
    \centering
    \caption{Real-flight vector RMSE against the sensor references.
        Moments are about the vehicle center of mass and use nominal sensor synchronization.
        Means weight recordings equally, independent of accepted sample count.}
    \label{tab:real_loading_rmse}
    \label{tab:real_force_rmse}
    \label{tab:real_moment_rmse}
    \begingroup
    \scriptsize
    \setlength{\tabcolsep}{1.5pt}
    \begin{tabular*}{\columnwidth}{@{\extracolsep{\fill}}l*{7}{r}@{}}
        \toprule
        \multicolumn{8}{l}{\textit{Force (N): near-sensor rope pulls}} \\
        Method & F01 & F02 & F03 & F04 & F05 & F06 & Mean \\
        \midrule
        VIMO-style
        & 1.340 & 1.434 & 1.337 & 1.519 & 1.349 & 1.448 & 1.405 \\
        HDVIO2-style
        & 0.655 & 0.685 & 0.638 & 0.805 & 0.616 & 0.737 & 0.689 \\
        Residual OFF
        & 1.356 & 1.352 & 1.329 & 1.441 & 1.325 & 1.360 & 1.360 \\
        Monolithic
        & 0.551 & 0.486 & 0.695 & \textbf{0.543} & 0.607 & 0.627 & 0.585 \\
        NeMO
        & 0.526 & 0.466 & 0.656 & 1.036 & 0.738 & 0.839 & 0.710 \\
        Ours
        & \textbf{0.463} & \textbf{0.379} & \textbf{0.547}
        & 0.643 & \textbf{0.577} & \textbf{0.539}
        & \textbf{0.525} \\
        \midrule
        \multicolumn{8}{l}{\textit{Moment (N\,m): separate rod-loading recordings}} \\
        Method & M01 & M02 & M03 & M04 & M05 & M06 & Mean \\
        \midrule
        Residual OFF
        & 0.2235 & 0.1659 & 0.2003 & 0.1932 & 0.1905 & 0.1970
        & 0.1951 \\
        Monolithic
        & 0.1999 & 0.1559 & 0.1586 & 0.1675 & 0.1708 & 0.1791
        & 0.1720 \\
        NeMO
        & 0.1774 & 0.1298 & 0.1025 & 0.0909 & 0.1128 & 0.1043
        & 0.1196 \\
        Ours
        & \textbf{0.1382} & \textbf{0.0956} & \textbf{0.0926}
        & \textbf{0.0802} & \textbf{0.0867} & \textbf{0.0883}
        & \textbf{0.0969} \\
        \bottomrule
    \end{tabular*}
    \par\vspace{2pt}
    \parbox{\columnwidth}{\footnotesize\raggedright
        Vector RMSE is the square root of the mean squared Euclidean error over valid samples.}
    \endgroup
\end{table}

In Table~\ref{tab:real_loading_rmse}, mean force RMSE is $0.525\,\mathrm{N}$, $10.3\%$ below Monolithic and $26.1\%$ below NeMO. Monolithic leads on F04. At nominal synchronization, mean moment RMSE is $0.0969\,\mathrm{N\,m}$, $43.6\%$ below Monolithic and $19.0\%$ below NeMO. WARP leads on moment-vector RMSE in all six recordings, and NeMO leads on yaw in each.

With the tare and mask fixed, we varied moment reference timestamps by $0$, $\pm20$, $\pm35$, and $\pm100\,\mathrm{ms}$. WARP scored $0.1173$, $0.0969$, and $0.0803\,\mathrm{N\,m}$ at $-35$, $0$, and $+35\,\mathrm{ms}$, respectively, with lower RMSE than Monolithic at all shifts. At $+100\,\mathrm{ms}$, NeMO scored $0.0815\,\mathrm{N\,m}$ and WARP $0.0891\,\mathrm{N\,m}$.

\revadd{In the M01 rod-loading sequence at nominal alignment, uncentered moment RMSE falls from $0.2235$ to $0.1382\,\mathrm{N\,m}$ for Residual OFF and Ours. After subtracting each method's mean error over the common support, RMS is $0.1506$ and $0.1295\,\mathrm{N\,m}$, respectively. Much of the improvement on this sequence reflects lower persistent bias.}

\subsection{\texorpdfstring{\revadd{Localized-Wind Response and Computation Cost (RQ3)}}{Localized-Wind Response and Computation Cost (RQ3)}}
\label{sec:exp_wind}

\subsubsection{Wind-field characterization}
\begin{figure}[t]
    \centering
    \includegraphics[width=\columnwidth]{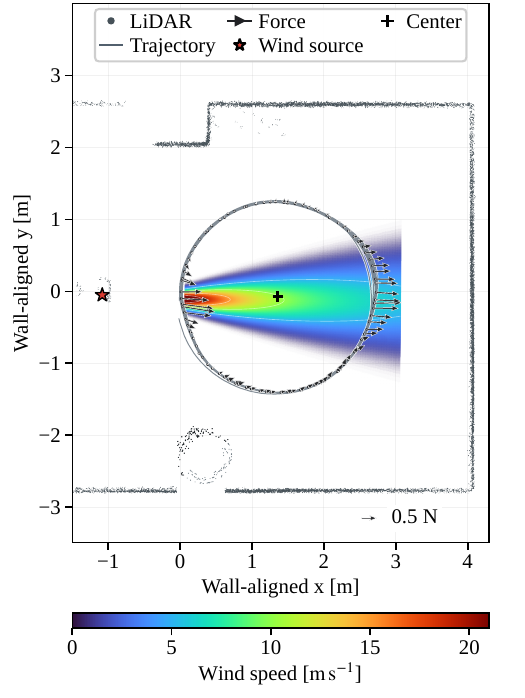}
    \caption{Localized wind and estimated disturbance response. Color is wind speed fitted from ten independent spatial measurements; arrows show cross-lap component medians of $4^\circ$-bin force peaks after a five-sample display mean. No wind-speed-to-force conversion is assumed.}
    \label{fig:wind_field_response}
\end{figure}

On the nominal-hover platform, the vehicle follows a circular trajectory through a localized air jet with its model frozen.
Wind speed is independently measured at ten locations, reaching $21.0\,\mathrm{m\,s^{-1}}$ at a point $1\,\mathrm{m}$ from the source.
Fig.~\ref{fig:wind_field_response} relates the estimated horizontal forces to this spatial wind field.
A scene-matched no-wind circular flight from the fitting data provides the existing reference recording.
\label{sec:exp_nominal_hover}
Two no-payload hover recordings on the same platform give mean per-recording force-vector RMS of $0.248\,\mathrm{N}$ ($F_z$: $0.227\,\mathrm{N}$), characterizing its nominal apparent-force output.

On the fixed wind-flight evaluation support, horizontal-force RMS is $0.311\,\mathrm{N}$, force-vector RMS is $0.390\,\mathrm{N}$, and moment-vector RMS is $0.0780\,\mathrm{N\,m}$.
These values are output magnitudes, not errors against an independent wrench reference.
At the maximum-mean $4^\circ$ phase bin in each fixed near-source/downstream sector, per-lap horizontal-force peaks are $1.034\pm0.136\,\mathrm{N}$ ($n=8$) and $0.812\pm0.335\,\mathrm{N}$ ($n=9$), respectively (mean $\pm$ sample SD).

\subsubsection{Onboard computation cost}

\begin{figure}[t]
    \centering
    \includegraphics[width=\columnwidth,trim=0 21bp 0 7bp,clip]{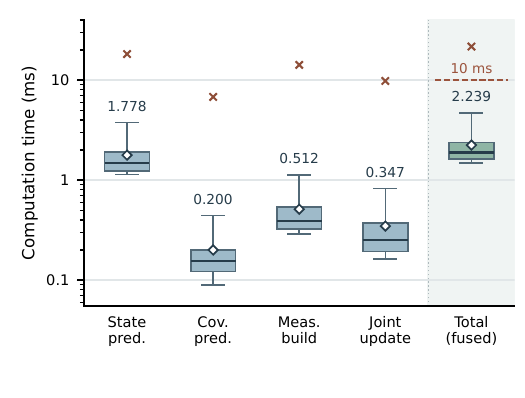}
    \caption{\revadd{Onboard computation time (log scale). Modules are profiled separately; Total uses the fused implementation. State prediction and measurement construction include learned dynamics and their Jacobians. Diamonds/numbers: means; lines: medians; boxes: interquartile ranges; whiskers: 5th--95th percentiles; crosses: maxima. The $10\,\mathrm{ms}$ budget applies only to Total.}}
    \label{fig:wind_computation_time}
\end{figure}

\revadd{A frozen single-ESKF implementation is replayed on an Intel Core i3-N305 onboard computer (external USB Type-C power; JAX CPU, float64). After compilation and warm-up, five paired runs of $6{,}653$ preprocessed samples yield $33{,}265$ timings per module and for the fused implementation (Fig.~\ref{fig:wind_computation_time}). The fused update has mean/median times of $2.239/1.883\,\mathrm{ms}$ and 95th/99th percentiles of $4.661/6.100\,\mathrm{ms}$. Its maximum is $21.650\,\mathrm{ms}$, with $15/33{,}265$ updates ($0.0451\%$) exceeding the $10\,\mathrm{ms}$ budget for $100\,\mathrm{Hz}$ operation.}

\revadd{The separately compiled and synchronized profiling path averages $2.839\,\mathrm{ms}$ per update; its module times are not an additive decomposition of the fused update. Timing includes dispatch and synchronization, excluding preprocessing, LIO, communication, host-output copying, and file I/O; it does not measure end-to-end sensing latency.}

%% file: sections/conclusion.tex
\section{Conclusion}

We presented WARP, which constrains the learned internal wrench through rotor geometry and motion-dependent aerodynamics. A joint fit on unloaded flights identifies the corrections and selected calibration parameters, and the ESKF uses the frozen model to estimate the remaining external wrench. In SITL, WARP lowered unloaded apparent-force RMS from $0.348$ to $0.122\,\mathrm{N}$ relative to the monolithic model with the same ESKF and retained near-unit responses to sustained single-axis loads. In real flight, a model fitted to two unloaded flights reduced mean vector RMSE for force and center-of-mass moment against onboard sensor references. In the M01 rod-loading sequence at nominal synchronization, reduced bias accounted for much of the moment RMSE improvement over Residual OFF. In localized wind, horizontal force estimates followed a consistent spatial pattern across laps. In onboard CPU replay, 99.95\% of updates completed within the $10\,\mathrm{ms}$ budget for $100\,\mathrm{Hz}$ operation.